\documentclass[10pt,twocolumn,letterpaper]{article}

\usepackage[pagenumbers]{cvpr}      %
\usepackage{cuted} %

\usepackage{currfile} %

\usepackage{caption} %
\definecolor{cvprblue}{rgb}{0.21,0.49,0.74}
\usepackage[pagebackref,breaklinks,colorlinks,allcolors=cvprblue]{hyperref}

\def\confName{CVPR}
\def\confYear{2027}

\title{BATPriors: Learning Behavior-Aware Trajectory Priors for End-to-End Autonomous Driving}

\author{Haojie Gui\\
Chongqing University\\
Chongqing, China\\
20202322@stu.cqu.edu.cn
\and
Kai Yang\\
Tsinghua University\\
Beijing, China\\
kaiyang0401@gmail.com
\and
Yuansheng Lian\\
Tsinghua University\\
Beijing, China\\
lys22@mails.tsinghua.edu.cn
\and
Anyou Wang\\
Tsinghua University\\
Beijing, China\\
wangay26@mails.tsinghua.edu.cn
\and
Ning Deng\\
Tsinghua University\\
Beijing, China\\
dengn26@mails.tsinghua.edu.cn
\and
Mengchi Cai\\
Tsinghua University\\
Beijing, China\\
caimengchi@tsinghua.edu.cn
\and
Junjie Zhang\\
Chongqing University\\
Chongqing, China\\
zhangjunjie587@gmail.com
\and
Xiaolin Tang\\
Chongqing University\\
Chongqing, China\\
tangxl0923@cqu.edu.cn
\and
Meng Li\\
Tsinghua University\\
Beijing, China\\
mengli@tsinghua.edu.cn
\and
Shen Li\thanks{Corresponding author.}\\
Tsinghua University\\
Beijing, China\\
sli299@tsinghua.edu.cn
}

\InputIfFileExists{glyphtounicode.tex}{}{}
\begin{document}
\maketitle
\begin{abstract}
A single driving scene may support multiple feasible maneuvers, yet existing driving datasets typically provide only one expert trajectory per scene. Learning a behavior-agnostic policy from such supervision is therefore ill-posed: deterministic regression averages over plausible modes, while winner-takes-all training requires reliable mode assignment and can suffer from sparse or biased supervision. Precomputed anchors restore explicit multimodality, but fixed path–speed patterns trade scene-specific coverage against online selection cost.
To address these challenges, we propose Learning Behavior-Aware Trajectory Priors (BATPriors), an end-to-end planning framework that generates scene-conditioned trajectory priors for distinct driving behaviors. Specifically, each learnable behavior query represents a combination of lateral and longitudinal maneuvers and attends to hidden representations from multiple layers of a vision-language model (VLM). 
The trajectory decoder transforms the behavior features into trajectory priors corresponding to different driving behaviors.
Building on behavior-conditioned trajectory priors, BATPriors generates multiple candidate trajectories for each driving behavior and refines them using local BEV features sampled within vehicle-geometry-aware regions. These features enhance the representation of the vehicle's spatial relationships with the road and surrounding traffic participants at future poses, providing local geometric information to guide trajectory refinement.
BATPriors achieves a PDMS of 92.7 on NAVSIM v1 and an EPDMS of 89.3 on NAVSIM v2.
\end{abstract}    
\section{Introduction}
\label{sec:intro}

\begin{figure}[t]
    \centering
    \includegraphics[width=\columnwidth]{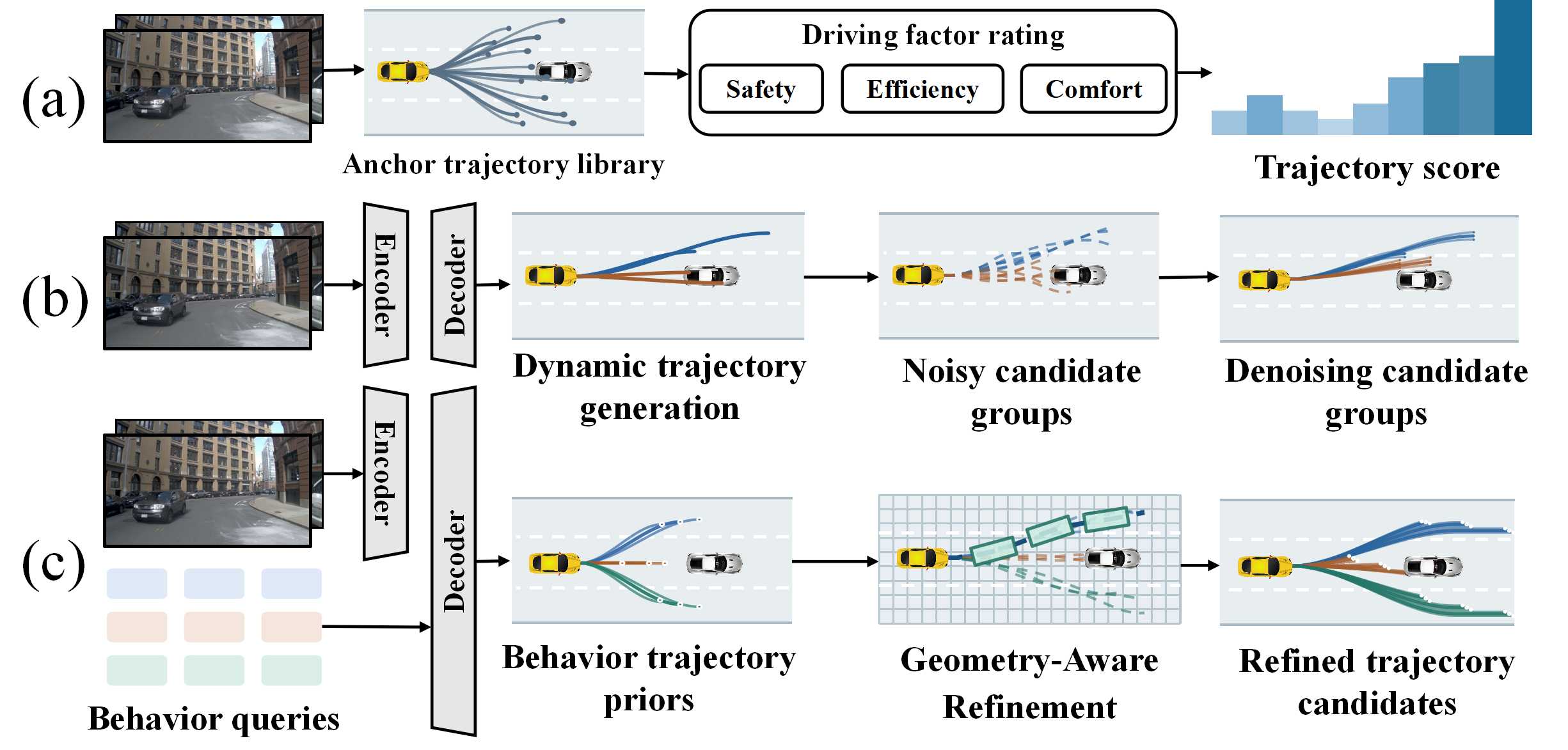}
    \caption{\textbf{Multimodal trajectory planning paradigms.}
    (a) Precomputed trajectory anchors are scored to select the final trajectory.
    (b) Scene-conditioned generation can yield candidate groups
    concentrated around a few behaviors.
    (c) BATPriors generates scene-conditioned priors indexed by
    lateral maneuvers and longitudinal speed strategies, then refines
    candidates around each prior using vehicle-aligned BEV features.}
    \label{fig:paradigms}
\end{figure}

In recent years, end-to-end autonomous driving has attracted increasing attention by directly mapping sensory observation to future trajectories or control actions~\cite{uniad,vad,transfuser}, thereby reducing the error accumulation of conventional modular pipelines.
However, a driving scene can admit multiple feasible behaviors, yet driving datasets typically record only one expert trajectory per scene~\cite{interaction-survey}.
This leaves alternative behaviors without direct supervision~\cite{distilldrive}.
In complex traffic scenarios, relying on a single predicted trajectory can lead to overconfident predictions.

To capture the multimodality of driving behaviors within the same traffic scene, multimodal planning generates candidate trajectories corresponding to different behavioral modes, thereby expanding the coverage of possible driving decisions.
Existing multimodal planning methods typically select candidate trajectories from precomputed trajectory libraries or generate them dynamically based on the current scene~\cite{gtrs,genad}, as illustrated in Fig.~\ref{fig:paradigms}(a)--(b). Scene-conditioned generation adapts candidate trajectories to the local road geometry and traffic conditions~\cite{goalflow}.
However, if candidate generation is not explicitly structured around distinct behavior modes, multiple candidates may cluster around the same maneuver and strategy, leaving other feasible combinations underrepresented.
Therefore, a key challenge in multimodal planning is to ensure that a limited set of candidate trajectories covers diverse combinations of lateral maneuvers and longitudinal strategies.

To address this challenge, we propose Learning Behavior-Aware Trajectory Priors (BATPriors), which leverages a VLM to jointly encode visual observations and navigation instructions and generate scene-conditioned trajectory priors for diverse combinations of lateral maneuvers and longitudinal driving strategies.
These behavior-conditioned priors provide initial motion patterns for candidate generation.
To adapt the coarse priors to local road geometry and surrounding traffic, a diffusion planner samples and refines candidates around each prior using BEV features based on vehicle geometry.
Finally, a hybrid trajectory scorer selects the highest-scoring candidate as the final planning trajectory. 

The contributions are summarized as follows:
\begin{itemize}
    \item We introduce behavior-conditioned trajectory priors that organize candidate generation around distinct combinations of lateral maneuvers and longitudinal strategies. By supervising each behavior query with matching expert demonstrations across scenes, our method learns diverse scene-conditioned priors from single-trajectory supervision. 

    \item We develop a diffusion-based planner that generates multiple candidates around each behavior-conditioned prior and refines them using local BEV features sampled according to the vehicle geometry at future poses. 

    \item BATPriors achieves a PDMS of 92.7 on NAVSIM v1 and an EPDMS of 89.3 on NAVSIM v2, both on the navtest split, demonstrating its effectiveness in multimodal trajectory planning.
\end{itemize}

\section{Related Work}
\textbf{End-to-End Autonomous Driving.} End-to-end autonomous driving frameworks, such as UniAD~\cite{uniad} and VAD~\cite{vad}, integrate perception and motion prediction into a unified planning framework~\cite{hdm,sparsedrive}. Building upon these advances, multimodal planning extends the planning space from a single trajectory to multiple candidates. VADv2~\cite{vadv2} and Hydra-MDP~\cite{hydra-mdp} select trajectories from precomputed libraries, restricting the diversity of candidate trajectories to the coverage of predefined trajectory vocabularies. SparseDriveV2~\cite{sparsedrivev2} addresses this limitation by constructing separate libraries of geometric paths and speed profiles, expanding trajectory coverage through their combinations.

To generate trajectories that adapt to scene-specific road geometry and traffic conditions, recent studies have explored generative planning approaches. DiffusionDrive~\cite{diffusiondrive} initializes a truncated diffusion process with offline-clustered trajectory anchors and refines them through scene-conditioned denoising. AnchDrive~\cite{anchdrive} extends this approach by combining static anchors with dynamically generated, scene-aware anchors, while DiffRefiner~\cite{diffrefiner} predicts coarse trajectories from scene context and subsequently refines them through diffusion. These methods incorporate scene information into trajectory initialization or refinement. In contrast, BATPriors learns scene-conditioned trajectory priors for explicit combinations of lateral maneuvers and longitudinal strategies, which serve as initialization for diffusion sampling. During refinement, the planner extracts vehicle-geometry-aware BEV features along candidate trajectories, incorporating road geometry and surrounding traffic information at the ego vehicle's predicted future poses.

\noindent\textbf{Vision–Language Models for Driving Planning.}
VLMs primarily facilitate trajectory planning through two mechanisms: high-level guidance and feature-level conditioning. In the former, VLMs provide intermediate plans or maneuver commands to guide downstream planners~\cite{drivevlm,senna}. In the latter, vision-language features directly condition diffusion-based planners for continuous trajectory generation~\cite{recogdrive,diffvla}. These mechanisms can be integrated into a coarse-to-fine planning framework, where coarse plans initialize trajectory candidates, which are subsequently refined using VLM and BEV features~\cite{lwdrive}.
Meanwhile, natural language offers an explicit means of scene understanding and safety reasoning in autonomous driving. Textual chain-of-thought reasoning allows models to describe traffic scenes, identify critical traffic participants, and anticipate the consequences of alternative maneuvers before planning~\cite{c-cot}. Such reasoning can be further enhanced through structured feedback that explains why certain maneuvers are unsafe and how they can be corrected~\cite{safealign-vla}.

Building on the ability of vision--language models to capture planning-relevant scene context, BATPriors uses shared VLM features to generate trajectory priors for distinct driving behaviors within the same scene. Each scene-conditioned prior corresponds to a combination of a lateral maneuver and a longitudinal strategy and serves as an anchor for generating candidate trajectories. During training, each expert trajectory supervises only the prior associated with its behavior label. These behavior-aware priors subsequently initialize diffusion-based candidate generation across distinct driving modes.

\begin{figure*}[!t]
\centering
\includegraphics[width=\textwidth]{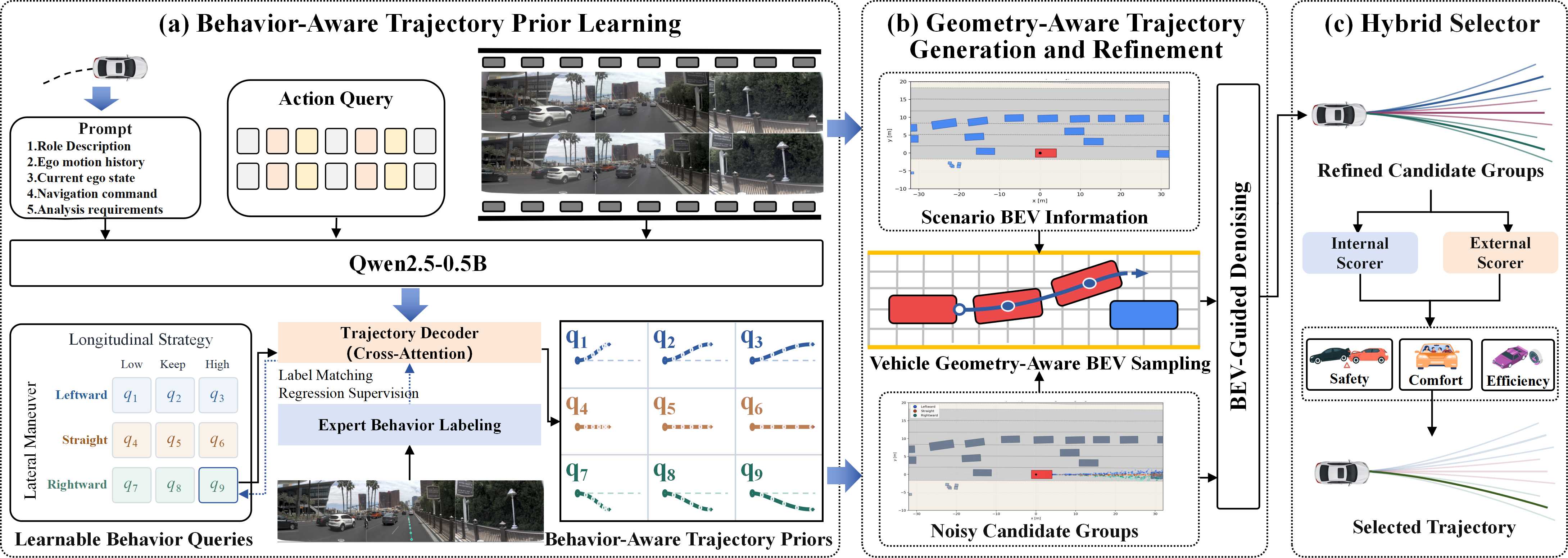}
\captionsetup{hypcap=false}
\caption{\textbf{Overall architecture of BATPriors.} 
\textbf{(a) Behavior-Aware Trajectory Prior Learning.} During training, the expert behavior label identifies the query whose decoded prior receives trajectory regression supervision. At inference, all behavior queries attend to VLM-encoded scene features via cross-attention to produce one scene-conditioned prior per behavior mode.
\textbf{(b) Geometry-Aware Trajectory Generation and Refinement.}
We replicate and perturb each prior to form a group of noisy candidates.
At each pose along a candidate trajectory, we sample local features from the current BEV feature map within a region defined by the vehicle's length and width and oriented along its heading. Colors distinguish lateral maneuvers across the prior, noisy, and refined trajectory groups.
\textbf{(c) Hybrid Selector.}
The internal and external scorers independently evaluate the same refined candidates. The selector returns the trajectory with the highest sum of normalized scores.}
\label{fig:architecture}
\end{figure*}

\section{Methodology}
\subsection{Framework Overview}
As shown in Fig.~\ref{fig:architecture}, BATPriors uses a VLM to encode multi-view observations, ego-motion information, and navigation instructions. Each behavior query attends to features from multiple VLM layers to generate a scene-conditioned trajectory prior for a distinct combination of a lateral maneuver and a longitudinal strategy. The planner samples multiple candidates around each prior and refines them through diffusion, guided by local BEV features sampled according to the vehicle's position and heading at each predicted pose. The planner combines the scores from the internal and external scorers to select the best candidate as the final trajectory.

\subsection{Behavior-Aware Trajectory Prior Learning}
The BATPriors module assigns a learnable query vector to each driving behavior mode, defined by a combination of lateral and longitudinal maneuvers. Specifically, each query vector aggregates scene information relevant to its associated behavior from latent planning features across multiple layers of the VLM.  Moreover, the decoder maps the resulting features to a scene-conditioned trajectory prior for each mode. During training, the trajectory regression supervision technique is used only to the prior branch that matches the expert trajectory’s behavior label. Consequently, the corresponding query can extract the VLM features needed to generate trajectories for its assigned behavior.

Let \(\mathcal{B}_{\mathrm{lat}}\) and \(\mathcal{B}_{\mathrm{lon}}\) denote the sets of lateral and longitudinal maneuvers, respectively. Thus, each driving behavior mode is represented as an ordered pair:

\begin{equation}
\begin{aligned}
b = (b_{\mathrm{lat}}, b_{\mathrm{lon}}) \in \mathcal{B}_{\mathrm{lat}} \times \mathcal{B}_{\mathrm{lon}}
\end{aligned}
\end{equation}

In addition, a distinct learnable query vector \(\mathbf{q}_b\) is assigned to each maneuver pair \(b\). For example, one mode combines leftward motion with reduced longitudinal progress relative to a constant-speed reference. To provide visual context for these behavior queries, a dual-tower visual encoder consisting of DINOv2\cite{DINOv2} and SigLIP\cite{SigLIP} extracts features from the current and historical frames. The resulting visual embeddings  \(\mathbf E_{\mathrm{vis}}\), together with textual embeddings  \(\mathbf E_{\mathrm{text}}\) encoding the ego-vehicle state and navigation command and the learnable Vectors  \(\mathbf A\), are jointly processed by the LLM backbone.

Let \(\mathbf L^i\) denote the latent planning features extracted from the \(i\)-th selected layer of the VLM backbone, where \(i=1,\ldots,M\) and \(M\) is the number of selected layers:
\begin{equation}
\{\mathbf L^i\}_{i=1}^{M}
=\operatorname{VLM}(\mathbf E_{\mathrm{vis}},
\mathbf E_{\mathrm{text}},\mathbf A)
\end{equation}

To obtain behavior-conditioned representations, each learnable query \(\mathbf q_b\) progressively attends to the latent features from the selected VLM layers. Starting from \(\mathbf q_b^0=\mathbf q_b\), the query is updated through cross-attention:
\begin{equation}
\mathbf q_b^i
=\operatorname{CrossAttn}\left(
\mathbf q_b^{i-1},\mathbf L^i,\mathbf L^i
\right),\quad i=1,\ldots,M
\end{equation}

The final query \(\mathbf q_b^M\) encodes the latent features relevant to maneuver mode \(b\). We replicate it across \(T\) future steps and add temporal positional embeddings \(\mathbf e_t\) to form the decoder input. The temporal decoder \(\mathcal D_{\mathrm{temp}}\) then predicts longitudinal, lateral, and heading residuals relative to a constant-speed reference trajectory \(\mathbf P^{\mathrm{cv}}\). The behavior-conditioned trajectory prior is obtained as
\begin{equation}
\begin{aligned}
\Delta\mathbf P_b
&=\mathcal D_{\mathrm{temp}}
\left(\{\mathbf q_b^M+\mathbf e_t\}_{t=1}^{T}\right)\\
\mathbf P_b
&=\mathbf P^{\mathrm{cv}}+\Delta\mathbf P_b
\end{aligned}
\end{equation}
where \(\Delta\mathbf P_b=\{(\Delta s_t,\Delta n_t,\Delta\theta_t)\}_{t=1}^{T}\) denotes the predicted waypoint-wise residuals.

We supervise only the trajectory prior from the branch corresponding to the expert behavior mode \(b\), using a combination of residual and absolute trajectory losses:
\begin{equation}
\mathcal{L}
=0.5\mathcal{L}_{\mathrm{res}}(b)
+0.5\mathcal{L}_{\mathrm{abs}}(b)
\end{equation}
where \(\mathcal{L}_{\mathrm{res}}\) combines the \(L_1\) errors of the longitudinal and lateral residuals with the absolute heading error, while \(\mathcal{L}_{\mathrm{abs}}\) measures the mean squared error between the reconstructed and ground-truth positions. $b$ denotes the behavior mode assigned to the expert trajectory. Both loss terms are evaluated only for the trajectory prior predicted by the branch corresponding to $b$.

\subsection{Geometry-Aware Trajectory Generation and Refinement}
The behavior-aware trajectory priors provide scene-conditioned initializations for distinct driving modes. To capture variations within each mode, we generate multiple candidates around each prior through diffusion-based sampling and refine them using local BEV features extracted according to the vehicle geometry at future poses.

Specifically, for each behavior-specific prior, we independently sample \(G\) Gaussian noise vectors \(\boldsymbol{\epsilon}_{b,g}\) to initialize diverse candidates centered around the same prior. At each denoising step, a rectangular sampling region is constructed at every future waypoint along each candidate trajectory. Each region is centered at the predicted position, aligned with the vehicle heading, and sized according to the vehicle dimensions with additional clearance. Then, the sampling coordinates are transformed into the BEV frame, and we aggregate the extracted features through masked average pooling:
\begin{equation}
\begin{aligned}
\mathbf v_\ell=\frac{\sum_{j=1}^{J}m_{\ell j}\mathbf f_{\ell j}}{\max\!\left(\sum_{j=1}^{J}m_{\ell j},\,10^{-6}\right)}
\end{aligned}
\end{equation}
where \(m_{\ell j}\) is a binary mask indicating the validity of the \(j\)-th sampling location at waypoint \(\ell\), and \(\mathbf f_{\ell j}\in\mathbb R^C\) denotes its corresponding BEV feature. Each vehicle-aligned sampling region spans \(L_{\mathrm{lon}}\) longitudinally and \(L_{\mathrm{lat}}\) laterally, accounting for the vehicle dimensions with additional clearance. We discretize the region into a uniform \(N_{\mathrm{lon}}\times N_{\mathrm{lat}}\) grid and sample $C$-dimensional BEV features at the cell centers, yielding \(J=N_{\mathrm{lon}}N_{\mathrm{lat}}\) feature vectors per waypoint.

To aggregate the waypoint-level BEV features into a trajectory-level representation, we predict waypoint weights from the candidate trajectory embedding \(\mathbf h\in\mathbb R^C\). The weighted features are then fused with the candidate embedding through a residual connection:
\begin{equation}
\begin{aligned}
\mathbf a &= \operatorname{softmax}
\left(\mathbf W_a\mathbf h+\mathbf b_a\right)\\
\mathbf h_{\mathrm{BEV}}
&=\mathbf h+\phi_o\left(
\sum_{\ell=1}^{N_{\mathrm w}}a_\ell\mathbf v_\ell
\right)
\end{aligned}
\end{equation}
where \(\mathbf a=(a_1,\ldots,a_{N_{\mathrm w}})\) contains the waypoint weights, \(N_{\mathrm w}=8\) is the number of waypoints, and \(\mathbf W_a\), \(\mathbf b_a\), and \(\phi_o\) are learnable parameters.

At denoising iteration \(r\), the decoder takes the BEV-enhanced candidate embedding \(\mathbf h_{\mathrm{BEV}}\) as its query. The resulting representation is further modulated by the diffusion timestep embedding associated with \(k_r\), yielding \(\widetilde{\mathbf h}_r\) for trajectory refinement.

The regression head predicts waypoint-wise longitudinal, lateral, and heading residuals from \(\widetilde{\mathbf h}_r\). The predicted offsets are transformed from the local frame of each behavior-specific prior waypoint to reconstruct the trajectory, \emph{i.e.},
\begin{equation}
\widehat{\mathbf p}_{\ell}^{(r)}
=
\mathbf p_{\ell}^{\mathrm{ref}}
+
\mathbf R(\theta_{\ell}^{\mathrm{ref}})
\begin{bmatrix}
\Delta s_{\ell}^{(r)}\\
\Delta n_{\ell}^{(r)}
\end{bmatrix}
\end{equation}
where \(\mathbf p_{\ell}^{\mathrm{ref}}\) and \(\theta_{\ell}^{\mathrm{ref}}\) denote the position and heading of the \(\ell\)-th prior waypoint, respectively, and \(\mathbf R\) is the planar rotation matrix. 

To train the timestep-conditioned residual predictor, \(G\) supervision groups are constructed using the same unperturbed behavior-specific priors. Let \(\Delta\mathbf P^\star\) denote the residual between the expert trajectory and its matched prior. For each group \(j\), we define
\begin{equation}
\begin{aligned}
\rho_j &= \frac{j}{G}\\
\Delta\mathbf P_{\mathrm{target}}^{(j)}
&= \rho_j\Delta\mathbf P^\star\\
k_j&=\operatorname{round}\left(T(1-\rho_j)\right)
\end{aligned}
\end{equation}
where \(j\) is the index of each group. \(\rho_j\) represents the correction ratio of the corresponding supervision group, while \(k_j\) denotes its associated diffusion timestep, with \(T\) representing the total number of diffusion timesteps. All groups share the same unperturbed behavior-specific prior but are assigned different residual targets and timestep conditions. Specifically, a larger correction ratio corresponds to a smaller timestep index, indicating supervision closer to the terminal stage of the reverse diffusion process. The final group is supervised using the full residual between the expert trajectory and its matched prior. Only the branch corresponding to the expert behavior mode (b) is supervised, using equally weighted residual and planar position losses.

\begin{equation}
\mathcal L=
\frac{1}{G}\sum_{j=1}^{G}
\left(
0.5\,\mathcal L_{\mathrm{res}}^{(j)}(b)
+
0.5\,\mathcal L_{\mathrm{abs}}^{(j)}(b)
\right)
\end{equation}
The residual loss measures the discrepancy between the predicted offsets and \(\rho_j\Delta\mathbf P^\star\), while the position loss compares the reconstructed waypoints with the corresponding group-specific target positions.

\subsection{Hybrid Trajectory Selector}

To select the final planning trajectory from the refined candidates, we employ a scene-conditioned trajectory scorer. Each candidate is augmented with a sinusoidal slot encoding representing its driving intention. We extract local BEV features along the candidate's future poses using heading-aligned sampling regions and fuse them with surrounding-agent and ego-vehicle features through cross-attention. The resulting representation is decoded into criterion-specific scores for trajectory evaluation.

Following DriveSuprim~\cite{drivesuprim}, we use different training objectives for continuous and discrete driving evaluation criteria:
\begin{equation}
\begin{aligned}
\mathcal L_{\mathrm{BCE}}
&=-\frac{1}{N}\sum_{i=1}^{N}
\left[
y_i\log\sigma(z_i)
+(1-y_i)\log(1-\sigma(z_i))
\right],\\
\mathcal L_{\mathrm{rank}}
&=\frac{1}{|\mathcal P|}
\sum_{(i,j)\in\mathcal P}
\max\left\{
0,\,
m-\operatorname{sign}(q_i-q_j)(z_i-z_j)
\right\}.
\end{aligned}
\end{equation}
where $N$ denotes the number of candidate trajectories, $y_i$ is the criterion-specific score provided by the simulation evaluator, $z_i$ is the logit predicted by the corresponding scoring head, and $\sigma(z_i)$ is the predicted score. 

In detail, the binary cross-entropy (BCE) loss is employed to supervise per-trajectory scores for drivable area compliance, no at-fault collision, driving comfort, and time-to-collision (TTC). For ego progress (EP), a pairwise margin ranking loss is adopted to learn the relative ordering of candidate trajectories. For each candidate pair $(i,j)\in\mathcal{P}$ within the same scene, the simulation-based progress scores $q_i$ and $q_j$ determine the ranking direction, which encourages the predicted progress logits to follow this ordering with a minimum margin $m$.

Finally, a hybrid scoring mechanism is adopted to rank candidate trajectories. The trained internal scorer and the frozen external scorer~\cite{drivor} independently evaluate the same candidate set, each assigning a composite score to every trajectory. To account for differences in scoring scales, we normalize the outputs of each scorer separately across the entire candidate set. The normalized scores are then fused with equal weights, and the highest-scoring trajectory is selected as the final planning output.

\section{Experiments}
\subsection{Experimental Setup}
\textbf{Datasets and Metrics.} We evaluate our model on the NAVSIM v1~\cite{navsim} and NAVSIM v2~\cite{navsim-v2} benchmarks. The NAVSIM v1 test split contains 12,146 scenes. For each scene, the model predicts a 4-second trajectory at 2 Hz. For NAVSIM v1, we use the Predictive Driver Model Score (PDMS) as the primary evaluation metric. PDMS combines five components: no at-fault collision (NC), drivable-area compliance (DAC), ego progress (EP), time to collision (TTC), and driving comfort (C). For NAVSIM v2, we use the Extended Predictive Driver Model Score (EPDMS). It extends PDMS with additional criteria for driving-direction compliance, traffic-light compliance, and continuity across successive planned trajectories.

\textbf{Behavior Mode Definition and Labeling.} We label expert trajectories using their time-weighted offsets from a constant-speed reference trajectory. The longitudinal thresholds correspond to the offsets induced by constant accelerations of \(\pm 0.5\,\mathrm{m/s^2}\) over the 4-second planning horizon. We estimate the lateral thresholds from training trajectories with absolute lateral offsets below \(1\,\mathrm{m}\). The lower and upper thresholds lie two standard deviations below and above the mean lateral offset of this subset, respectively. Following the lateral--longitudinal maneuver decomposition in~\cite{socialpooling}, we combine the three labels on each axis to obtain nine driving behavior modes.

\textbf{Implementation Details.} We conduct all experiments on a server equipped with four NVIDIA RTX A6000 GPUs. We train the model in three stages. First, we fine-tune the Qwen2.5-0.5B~\cite{qwen25} language backbone using low rank adaptation (LoRA)~\cite{lora}. The dual-tower visual encoder consists of frozen DINOv2 and SigLIP towers. Trajectory supervision trains each behavior query to adaptively extract scene features relevant to its assigned mode from the VLM. Second, the BEV scene encoder is frozen, and the diffusion generator is trained with behavior-specific trajectory priors as anchors. Third, we replace the trajectory prediction head of the second-stage model with a new scoring head and train the resulting model as the internal trajectory scorer. At inference, the internal scorer and an external scorer~\cite{drivor} adopted from prior work evaluate the same candidate trajectories. 

\begin{table*}[t]
    \centering
    \caption{Comparison of different methods on the NAVSIM-v1 navtest split.
    Abbreviations: NC (No at-fault Collision), DAC (Drivable Area Compliance), TTC (Time-to-Collision), C (Comfort), EP (Ego Progress), and PDMS (Predictive Driver Model Score)
    The best and second-best distinct scores in each metric are shown in
    \textbf{bold} and \underline{underlined}, respectively.}
    \label{tab:navsim_v1_comparison}
    \small
    \setlength{\tabcolsep}{4pt}
\begin{tabular*}{\textwidth}{@{\extracolsep{\fill}}lccccccc@{}}
        \toprule
        Method & Venue & NC $\uparrow$ & DAC $\uparrow$ & TTC $\uparrow$
        & C $\uparrow$ & EP $\uparrow$ & PDMS $\uparrow$ \\
        \midrule
        \multicolumn{8}{@{}c@{}}{
            \textit{Vision-Based End-to-End Methods}
        } \\
        \midrule
        DiffusionDrive~\cite{diffusiondrive} & CVPR 2025
        & 98.2 & 96.2 & 94.7 & \textbf{100.0} & 82.2 & 88.1 \\

        ManeuverFlow~\cite{maneuverflow} & arXiv 2026
        & 98.4 & 98.0 & 95.2 & \textbf{100.0} & 85.4 & 90.6 \\
        Hydra-MDP++~\cite{hydra-mdp++} & arXiv 2025
        & 98.6 & \underline{98.6} & 95.1 & \textbf{100.0}
        & 85.7 & 91.0 \\
        SGDrive~\cite{sgdrive} & CVPR 2026
        & 98.6 & 97.8 & 96.2 & \textbf{100.0} & 85.8 & 91.1 \\
        DiffusionDriveV2~\cite{diffusiondrivev2} & arXiv 2025 & 98.3 & 97.9 & 94.8 & \underline{99.9} & 87.5 & 91.2 \\
        iPad~\cite{ipad} & IEEE RA-L 2026
        & 98.6 & 98.3 & 94.9 & \textbf{100.0}
        & \underline{88.0} & 91.7 \\
        SparseDriveV2~\cite{sparsedrivev2} & ECCV 2026
        & 98.5 & 98.4 & 95.0 & \underline{99.9}
        & \textbf{88.6} & 92.0 \\

        \midrule
        \multicolumn{8}{@{}c@{}}{
            \textit{Vision-Language-Action Methods}
        } \\
        \midrule
        AutoVLA~\cite{autovla} & NeurIPS 2025
        & 98.4 & 95.6 & \textbf{98.0} & \underline{99.9} & 81.9 & 89.1 \\
        DriveVLA-W0~\cite{drivevla-w0} & ICLR 2026
        & 98.7 & \textbf{99.1} & 95.3 & 99.3 & 83.3 & 90.2 \\
        ReCogDrive~\cite{recogdrive} & ICLR 2026
        & 97.9 & 97.3 & 94.9 & \textbf{100.0} & 87.3 & 90.8 \\
        LWDrive~\cite{lwdrive} & arXiv 2026
        & 98.8 & 98.4 & 96.2 & 99.8 & 87.3 & 92.0 \\
        LatentVLA~\cite{latentvla} & arXiv 2026
        & \underline{98.9} & 98.2 & 95.2 & \textbf{100.0} & 88.2 & \underline{92.4} \\

        \midrule
        \multicolumn{8}{@{}c@{}}{
            \textit{World-Model-Based Methods}
        } \\
        \midrule
        WoTE~\cite{wote} & ICCV 2025
        & 98.5 & 96.8 & 94.9 & \underline{99.9} & 81.9 & 88.3 \\
        DriveWorld-VLA~\cite{driveworld-vla} & ICML 2026
        & \textbf{99.1} & 98.2 & 96.1 & \textbf{100.0} & 85.9 & 91.3 \\

        \midrule
        \textbf{BATPriors (Ours)} & --
        & \underline{98.9} & \textbf{99.1} & \underline{96.5}
        & 99.7 & 87.7 & \textbf{92.7} \\
        \bottomrule
    \end{tabular*}
\end{table*}

\subsection{Experimental Results}
\textbf{Quantitative Results on NAVSIM-v1.}  As shown in Table ~\ref{tab:navsim_v1_comparison}, BATPriors achieves a PDMS of 92.7 on the NAVSIM-v1 navtest split. We first compare BATPriors with two closely related generative planners, DiffusionDriveV2 and ManeuverFlow. DiffusionDriveV2 initializes diffusion with predefined trajectory anchors, while ManeuverFlow generates candidates by conditioning a flow-based model on maneuver modes. In contrast, BATPriors initializes diffusion with scene-conditioned trajectory priors corresponding to distinct combinations of lateral maneuvers and longitudinal speed strategies. BATPriors outperforms DiffusionDriveV2 and ManeuverFlow by 1.5 and 2.1 PDMS points, respectively.
Compared with other trajectory refinement methods and representative baselines, BATPriors achieves the highest overall PDMS among the compared methods and a joint-highest DAC, while remaining competitive in NC and TTC.

\textbf{Quantitative Results on NAVSIM-v2.}
As shown in Table~\ref{tab:navsim_v2_navtest}, BATPriors achieves the highest overall EPDMS among all methods in the table, surpassing EponaV2 by 0.4 points. It also ranks first in NC, DAC, TLC, EP, and TTC, demonstrating particularly strong performance in drivable area compliance (99.0) and ego progress (90.4). 
Compared with DiffusionDrive and DiffusionDriveV2, two closely related diffusion-based planners that generate candidates from predefined trajectory anchors, BATPriors employs scene-conditioned trajectory priors indexed by combinations of lateral maneuvers and longitudinal speed strategies, achieving EPDMS improvements of 1.1 and 1.8 points, respectively.

\begin{table*}[t]
    \centering
    \caption{Planning performance on the NAVSIM-v2 navtest split.
    Abbreviations: NC (No at-fault Collision), DAC (Drivable Area Compliance), DDC (Driving Direction Compliance), TLC (Traffic Light Compliance), EP (Ego Progress), TTC (Time-to-Collision), LK (Lane Keeping), HC (Human Comfort), EC (Extended Comfort), and EPDMS (Extended Predictive Driver Model Score).
    The highest and second-highest distinct scores in each column are shown in \textbf{bold} and \underline{underlined}, respectively.}
    \label{tab:navsim_v2_navtest}
    \small
    \setlength{\tabcolsep}{4pt}
\begin{tabular*}{\textwidth}{@{\extracolsep{\fill}}ll*{10}{c}@{}}
        \toprule
        Method & Venue
        & NC & DAC & DDC & TLC & EP & TTC & LK & HC & EC & EPDMS \\
        \midrule
        \multicolumn{12}{@{}c@{}}{
            \textit{Vision-Based End-to-End Methods}
        } \\
        \midrule
        DiffusionDrive~\cite{diffusiondrive} & CVPR 2025
        & 98.2 & 96.2 & \underline{99.5} & 99.8 & 87.4 & 97.3
        & 96.9 & \textbf{98.4} & \underline{87.7} & 88.2 \\
        DiffusionDriveV2~\cite{diffusiondrivev2} & arXiv 2025
        & 97.7 & 96.6 & 99.2 & 99.8 & \underline{88.9} & 97.2
        & 96.0 & 97.8 & \textbf{91.0} & 87.5 \\
        SGDrive~\cite{sgdrive} & CVPR 2026
        & 98.6 & 94.3 & \underline{99.5} & \underline{99.9} & 86.0 & 97.9
        & 96.1 & \underline{98.3} & 85.9 & 86.2 \\

        \midrule
        \multicolumn{12}{@{}c@{}}{
            \textit{Vision-Language-Action Methods}
        } \\
        \midrule
        DriveVLA-W0~\cite{drivevla-w0} & ICLR 2026
        & 98.4 & 95.2 & 99.4 & \underline{99.9} & 86.6 & 97.9
        & \textbf{97.8} & \underline{98.3} & 82.7 & 86.9 \\
        ExploreVLA~\cite{explorevla} & ECCV 2026
        & \underline{98.8} & 96.2 & \textbf{99.6} & 99.8 & 87.1 & 98.2
        & \textbf{97.8} & \underline{98.3} & 86.8 & 88.8 \\

        \midrule
        \multicolumn{12}{@{}c@{}}{
            \textit{World-Model-Based Methods}
        } \\
        \midrule
        WoTE~\cite{wote} & ICCV 2025 & 98.5 & 96.8 & 98.8 & 99.8 & 86.1 & 97.9 & 95.5 & \underline{98.3} & 82.9 & 87.7 \\
        PWM~\cite{pwm} & NeurIPS 2025 & \underline{98.8} & 95.9 & 99.4 & \underline{99.9} & 86.4 & \underline{98.4} & 97.6 & \underline{98.3} & 85.3 & 88.2 \\
        DriveLaW~\cite{drivelaw} & CVPR 2026 & 98.7 & 96.9 & \textbf{99.6} & 99.8 & 87.5 & 98.3 & 97.6 & \textbf{98.4} & 77.4 & 88.6 \\
        EponaV2~\cite{eponav2} & arXiv 2026
        & 98.5 & \underline{97.4} & \underline{99.5} & \underline{99.9}
        & 87.9 & 98.1 & \underline{97.7} & 98.2 & 77.4 & \underline{88.9} \\

        \midrule
        \textbf{BATPriors (Ours)} & --
        & \textbf{98.9} & \textbf{99.0} & 98.8 & \textbf{100.0}
        & \textbf{90.4} & \textbf{98.5} & 94.1 & 97.6 & 65.7 & \textbf{89.3} \\
        \bottomrule
    \end{tabular*}
\end{table*}

\begin{figure*}[t]
    \centering
    \includegraphics[width=\textwidth]{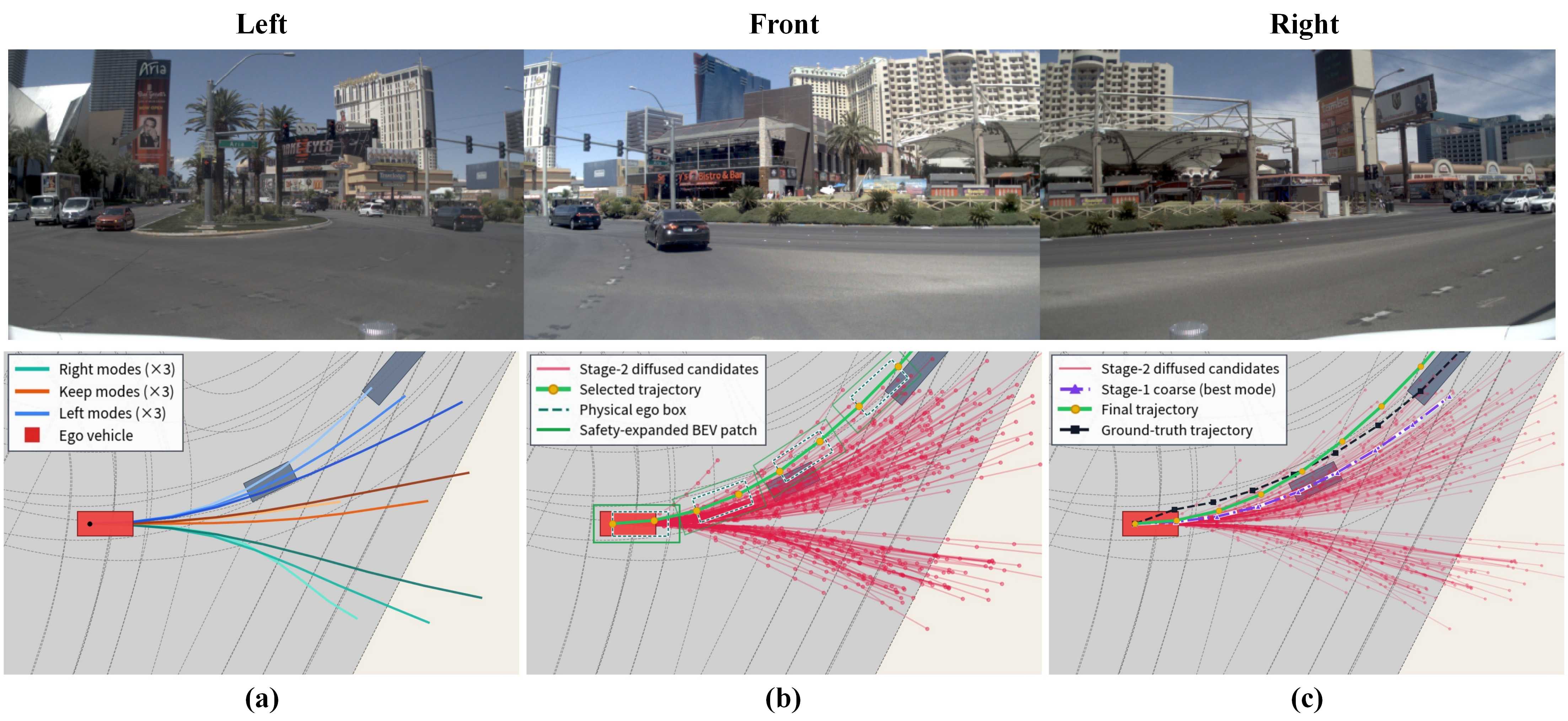}
    \caption{\textbf{Qualitative visualization of the BATPriors planning pipeline.} (a) Trajectory prior generation; (b) Candidate refinement; (c) Final trajectory selection.}
    \label{fig:qualitative_pipeline}
\end{figure*}

\textbf{Qualitative Evaluation on NAVSIM-v1.}
Fig.~\ref{fig:qualitative_pipeline} shows how BATPriors plans a left turn at an intersection. By pairing each lateral maneuver with multiple longitudinal speed strategies, the behavior-conditioned priors provide several ways to execute the turn while preserving other maneuver options. The refinement module samples BEV features around the ego vehicle's projected footprint along each candidate, providing local road geometry and traffic context for adjusting the candidate waypoints. In this example, the selected trajectory follows the expert's turning arc more closely than the corresponding coarse prior, while exhibiting a smoother initial segment than the expert trajectory.

\subsection{Ablation Study}
\begin{figure}[t]
    \centering
    \includegraphics[width=\columnwidth]{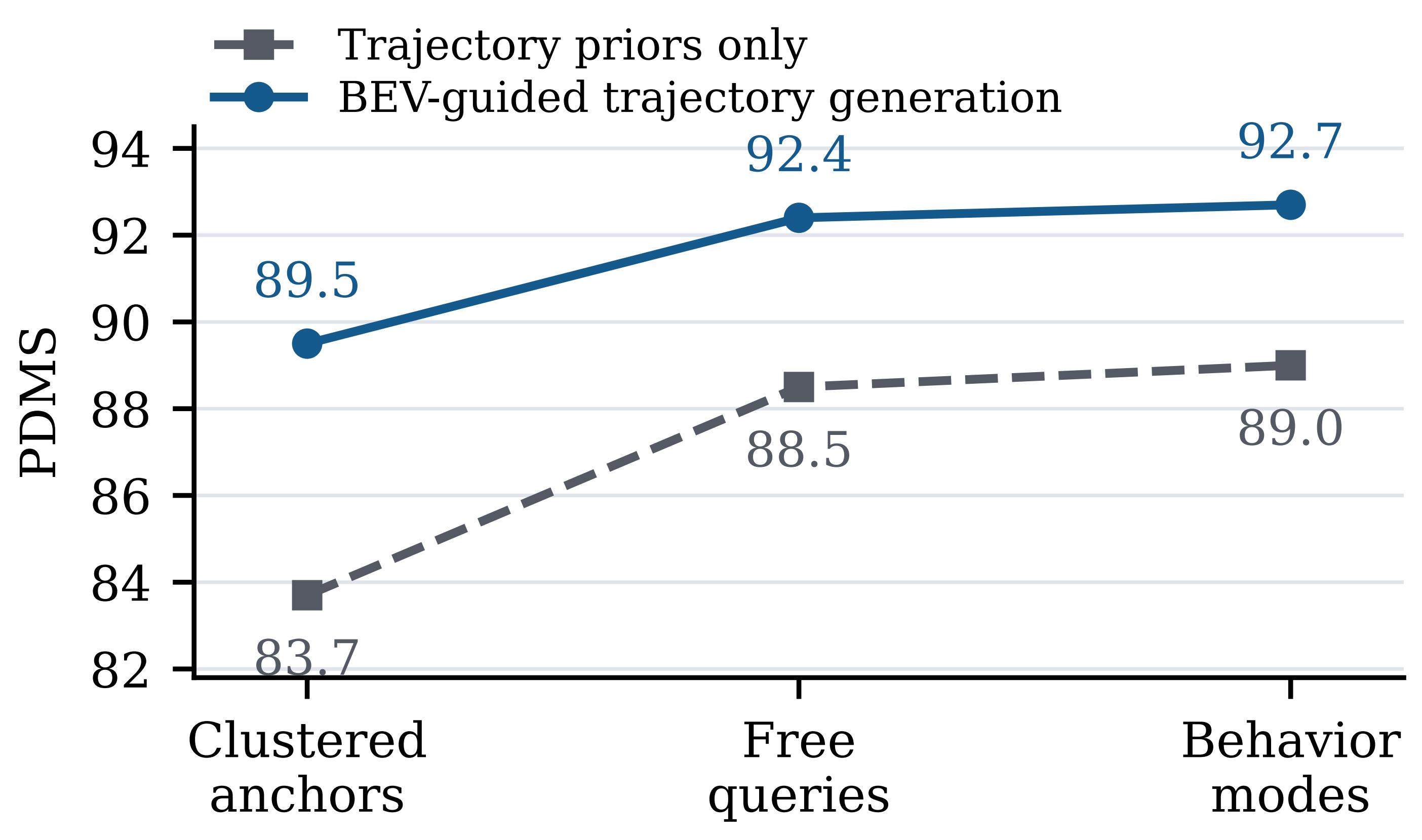}
    \caption{Effect of BEV-guided trajectory generation on PDMS for three trajectory prior variants on the NAVSIM v1 navtest split.}
    \label{fig:prior}
\end{figure}

\noindent\textbf{Comparison of Trajectory Prior Variants.} As shown in Fig.~\ref{fig:prior}, we compare three ways to construct trajectory priors. Clustered anchors reuse the precomputed trajectories from \cite{diffusiondrivev2} as priors in our pipeline. Both query-based variants decode scene-conditioned priors from VLM features. Free queries have no predefined behavior assignments, while each behavior-mode query is assigned to a specific combination of a lateral maneuver and a longitudinal speed strategy.

When scored directly without geometry refinement, clustered anchors, free queries, and behavior-mode queries achieve PDMS scores of 83.7, 88.5, and 89.0, respectively. The 4.8-point gain from Clustered anchors to free queries suggests that scene-conditioned priors provide better candidates for planning, explicit behavior assignments yield a further 0.5-point gain. This assignment strategy gives each query a distinct and well-defined behavioral role, encouraging the trajectory prior set to cover diverse driving modes and thereby improving overall planning performance.

After trajectory refinement and generation, the PDMS scores for the three prior variants improve by 5.8, 3.9, and 3.7 points, respectively. These consistent gains demonstrate that incorporating vehicle-geometry-aware BEV features enables the model to better capture surrounding scene context, thereby improving overall planning performance.

Moreover, behavior-mode queries generate candidates covering a broader range of driving behaviors than other prior variants under the same scene and candidate budget. Consequently, they maintain a higher overall PDMS after trajectory refinement and generation.

\begin{figure}[t]
    \centering
    \includegraphics[width=\columnwidth]{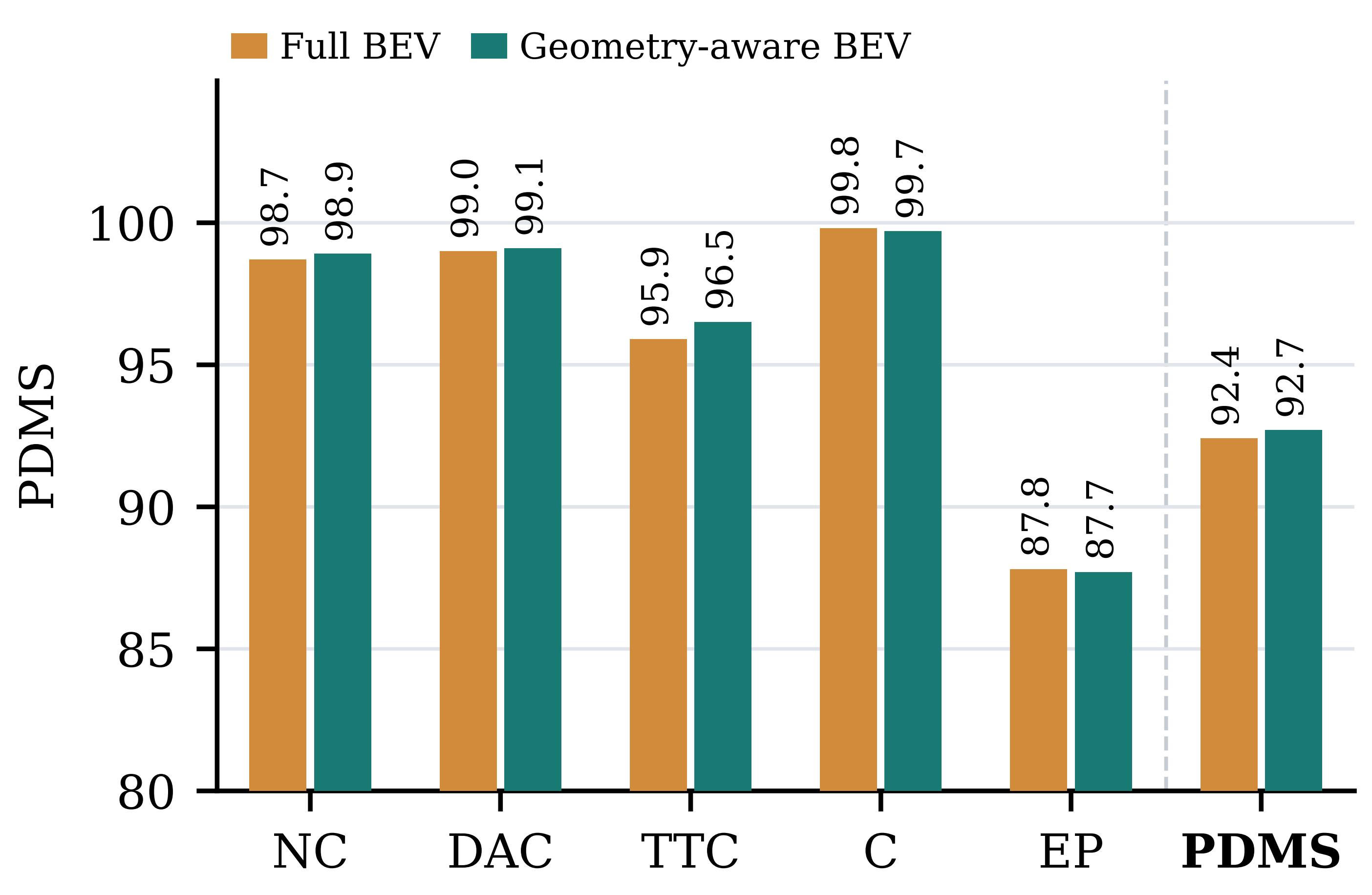}
    \caption{Effect of different BEV sampling strategies on trajectory refinement}
    \label{fig:BEV}
\end{figure}

\noindent\textbf{Comparison of Different BEV Features} As shown in Fig.~\ref{fig:BEV}, we compare two approaches to using BEV features to guide trajectory refinement. Full BEV conditions the refinement module on the entire BEV feature map. In contrast, Geometry-Aware BEV samples local features at each candidate waypoint within a region defined by the ego vehicle's dimensions and aligned with its heading.

Geometry-aware sampling improves PDMS from 92.4 to 92.7, with gains in the scene-related safety metrics, including TTC, NC, and DAC. This suggests that conditioning on the full BEV feature map may introduce irrelevant scene information that interferes with trajectory refinement. In contrast, geometry-aware BEV sampling focuses on local features around the vehicle's predicted future poses, providing more relevant spatial context for trajectory refinement.

\noindent\textbf{Comparison of Trajectory Selection Methods.}
Table~\ref{tab:ablation_selector} compares three strategies for ranking the same refined trajectory candidates. The internal and external scorers achieve PDMS values of 92.0 and 91.4, respectively. Combining their normalized scores raises PDMS to 92.7, outperforming the two scorers individually by 0.7 and 1.3 points, respectively. These results suggest that the two scorers provide complementary ranking signals for selecting trajectories with better overall planning performance.

\begin{table}[t]
    \centering
    \caption{Effect of different trajectory selection strategies on planning performance.}
    \label{tab:ablation_selector}
    \small
    \renewcommand{\arraystretch}{1.15}
    \setlength{\tabcolsep}{3pt}
    \begin{tabular*}{\columnwidth}{@{\extracolsep{\fill}}lrrrrrr@{}}
        \toprule
        Selector & NC & DAC & TTC & C & EP & PDMS \\
        \midrule
        Internal only & 98.6 & 98.4 & 95.4 & \textbf{99.9} & \textbf{88.2} & 92.0 \\
        External only & 98.7 & 98.3 & 95.6 & 99.5 & 86.6 & 91.4 \\
        Hybrid & \textbf{98.9} & \textbf{99.1} & \textbf{96.5} & 99.7 & 87.7 & \textbf{92.7} \\
        \bottomrule
    \end{tabular*}
\end{table}

\section{Conclusion}
We presented BATPriors, an end-to-end autonomous driving planning framework trained entirely through supervised learning. By associating each scene-conditioned trajectory prior with a distinct combination of lateral maneuver and longitudinal speed strategy, BATPriors generates candidates covering diverse driving behaviors with fewer trajectory anchors. These candidates are further refined through vehicle-aligned BEV diffusion, leveraging local road geometry and surrounding traffic context. A hybrid scorer then selects the final planning trajectory. Experiments on NAVSIM v1 and v2 demonstrate the effectiveness of BATPriors.

{
    \small
    \bibliographystyle{ieeenat_fullname}
    \bibliography{main}
}

\end{document}